# The Beginning of Timeline Engineering for Digital Wastewater Treatment Plants

Runze Xu[1,*]

[1]Department of Civil and Environmental Engineering, Water Technology Center, Hong Kong Branch of Chinese National Engineering Research Center for Control & Treatment of Heavy Metal Pollution, The Hong Kong University of Science and Technology, Hong Kong, China

[*]**Corresponding author:**

Runze Xu, E-mail: runzexu@ust.hk

“*Failure is the stepping stone to success.*” However, in our scientific and engineering society, few researchers record their failure data or processes, which may be essential to diversify the data horizons of frontier artificial intelligence (AI) models.[1] The same things have been happening in our wastewater treatment systems even when operators record every action. As long as effluent quality of wastewater treatment plants (WWTPs) meets discharge standards, no failure is recognized or reported, despite operators persistently adopting crude, resource-intensive and “anti-carbon neutrality” operating practices.[2] Therefore, operating history of WWTPs may be tedious stories for AI models rather than the “hidden data treasure” often touted by those who do not truly understand how such models learn. If we regard a WWTP as a living organism with a fixed timeline, what lessons can its historical timeline offer to AI models? In other words, how should we, as human engineers, truly use these timelines to inform and inspire AI models?

“*Time reveals all things.*” Here, I am pleased to propose the **Timeline Engineering for Digital WWTPs** to begin a new pathway to fully utilize the historical timeline of every WWTP at the dawn of the AI era. As the beginning of Timeline Engineering, this viewpoint introduces the rationale and procedures of this initiative and calls for the participation of more WWTPs.

## From Formulating Mechanistic Models back to Empirical Reasoning

From the 1980s to the 2000s, pioneering human experts synthesized the underlying principles of activated sludge processes into the Activated Sludge Models (ASMs).[3] By establishing a universal, mass-balanced mechanistic framework, ASMs enabled the design, optimization, and cross-plant transfer of wastewater treatment knowledge without costly real-world trial and error. However, this heavily simplified framework has reduced modeling itself to a piecemeal patchwork of Monod equations. For more than two decades, subsequent ASM extensions have achieved little conceptual breakthrough, and their practical value has been increasingly questioned since the rise of data-driven models.[4] When these mechanistic models were originally conceived,[3] sensors were scarce, operational records were fragmented, and computational power was severely limited. Unable to extract patterns directly from massive, unstructured operating timelines, researchers had to rely on expert prior knowledge to heavily compress high-dimensional, messy real-world processes into a handful of key state variables and differential equations. On the surface, the numbers “calculated” by mechanistic models can offer engineers immense psychological comfort, yet in reality, simulation accuracy is often little more than a game of tuning parameters and coefficients. Fortunately, setting these virtual numbers aside, many engineers still rely on their experience to manage “temperamental” WWTPs.

Before the advent of the AI era, an experienced human engineer relying on personal expertise to control a WWTP was often viewed as constrained by delayed responses, incomplete oversight, and other limitations. However, the emergence of AI agent clusters adept at learning human skills effectively addresses this challenge.[5] **Therefore, the foundational principle of Timeline Engineering is a shift from mechanistic model formulation back to empirical reasoning.** In an empirical reasoning process driven by AI agent clusters, numerous experienced, responsive digital wastewater engineers act simultaneously to address the three questions of when, how, and what.

- **When:** When should we intervene in the operating parameters of a WWTP?
- **How:** Once an intervention is deemed necessary, how should we adjust those operating parameters?
- **What:** What impacts will our intervention have on WWTP operation?

Rather than relying on mechanistic models for prediction, they project timeline branches using inherited human expertise. These projections have no so-called “correct answers” from mechanistic models to benchmark against, yet the repeated act of reasoning itself can generate unexpected data value for advancing AI models.

## How Three AI Councils Project a Branch

To realize the empirical reasoning process in Timeline Engineering, I propose a Three-Council AI framework corresponding to the when, how, and what questions, respectively (Fig. 1a). The AI councilors of the three AI councils consist of diverse AI agents from different providers, combining locally deployed open-source models and cloud-based APIs. Also referred to as “Timeline Engineers”, these AI councilors pool their collective intelligence within Timeline Engineering to analyze, intervene in, and reason over historical timeline snapshots of WWTPs, thereby generating previously nonexistent timeline branches. To ground their deliberations, the practical experience accumulated by wastewater engineers is codified into structured evidence bases that serve as the reasoning foundation for all three councils, functioning much like legal statutes in a courtroom. Councilors cite these engineering rules to support their proposals, cross-examinations, and branch projections. Alongside the three councils, a dedicated standalone agent termed the “*Timeline Keeper*” continuously monitors changes along both the original timeline and all projected timeline branches. Whenever it identifies a timeline cross-section where operational intervention may be warranted, the Timeline Keeper proactively convenes the First Council to initiate review. Personal AI agents such as Dot and Gemini Agent may be well suited to this role given their fast response times and always-on availability (Fig. 1b). The demo of Timeline Engineering is available at https://timeline.wastewater.stream.

**First Council (Initiation).** The First Council examines a historical timeline cross-section cut at a designated decision point, viewing only the operating history up to that cut while sealing off all subsequent records. Based on this cross-section, it determines whether intervention is warranted to maintain effluent compliance, mitigate exceedance risks, or reduce whole-plant energy consumption. Upon approval by councilors, it convenes the Second Council and transfers only the timeline cross-section and decision point, withholding its deliberations and rationale.

**Second Council (Decision).** Working solely from the transferred timeline cross-section, the Second Council independently evaluates alternative operating strategies within the capabilities of existing facilities, prioritizing stable effluent compliance followed by energy minimization. It either selects a single intervention or retains existing controls. An approved intervention is injected directly at the cross-section to fork a new timeline branch, and the complete operating instructions are transferred to the Third Council while the decision rationale and anticipated outcomes remain undisclosed.

**Third Council (Projection).** Starting from the intervened timeline cross-section, the Third Council projects the evolution of the new branch step by step toward the historical endpoint (the final timestamp of the recorded operating history), preserving the recorded influent conditions and all operating parameters outside the intervention. As each time step unfolds, it determines achievable equipment responses, effluent pollutant concentrations, and whole-plant energy consumption while maintaining mass and energy balances and process continuity. A projection step is rejected when proposed results conflict with recorded history, fixed historical inputs, or fundamental physical constraints, or when defective instructions fail to define a unique control action. If repeated verification failures prevent the full Third Council from advancing that step, it halts at the last recorded timestamp, reports the objective obstacle, and disbands to reconvene the Second Council. Once recorded, all branch outcomes become established history and remain strictly irreversible.

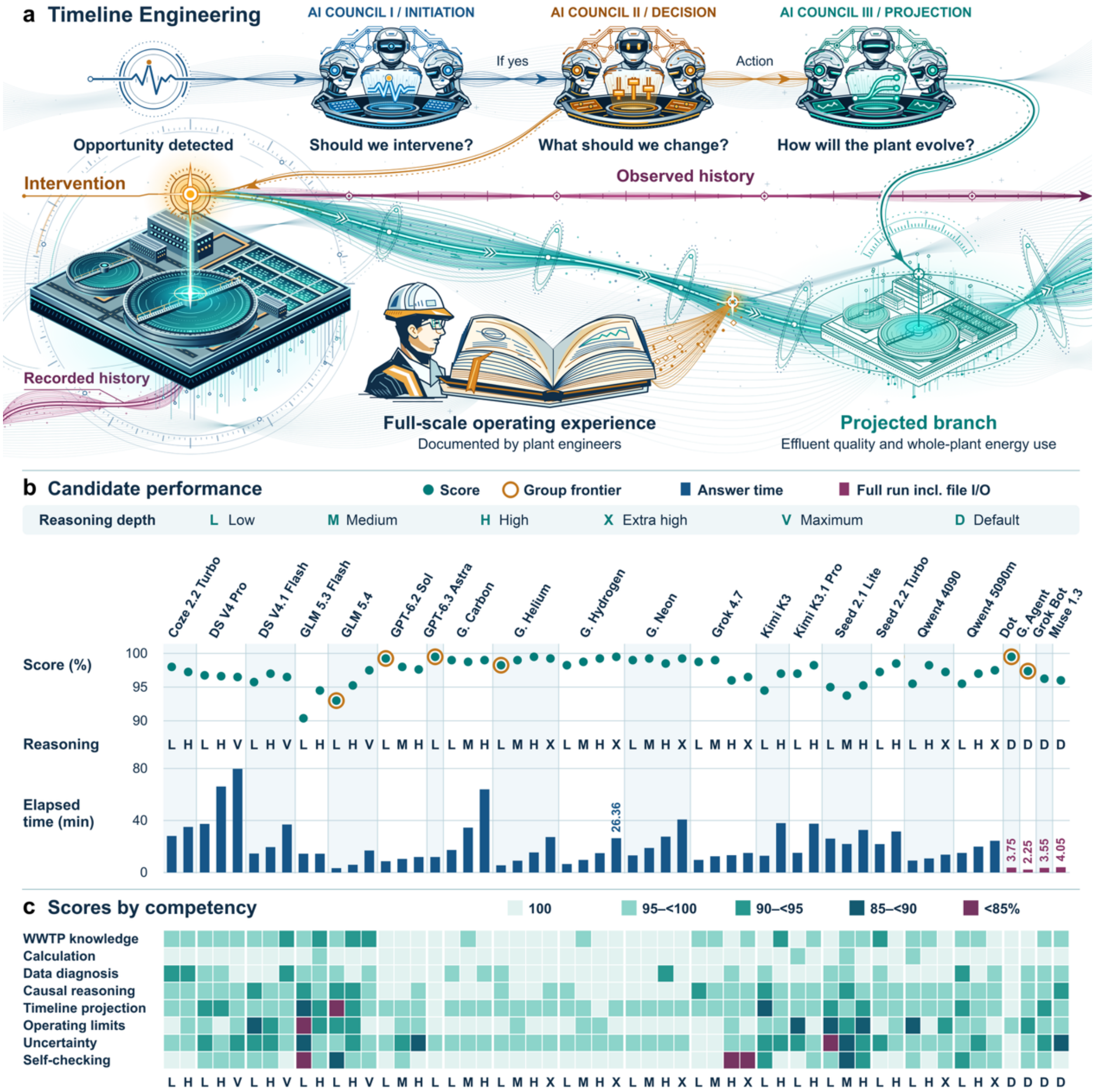

**Figure 1. Timeline Engineering for digital WWTPs and benchmarking of candidate Timeline Engineers.** (a) Conceptual framework illustrating how three AI councils draw on full-scale engineering experience to initiate an intervention, determine an operating action, and project the subsequent evolution of a historical timeline branch. (b) Overall benchmark scores and completion times across 55 candidate configurations at different reasoning settings. Blue bars represent cumulative answer times, and purple bars represent whole-benchmark completion times including file operations. Gold rings identify configurations on the score–time Pareto frontier within each timing category. (c) Normalized scores across eight engineering competencies, with columns aligned with panel b.

## Selecting Timeline Engineers

With the assistance of Gemini and ChatGPT, I developed a benchmark to identify AI models with sufficient knowledge and reasoning abilities to serve as candidate Timeline Engineers. The benchmark establishes a minimum entry threshold rather than exploring the upper limits of AI capabilities in wastewater treatment. It assesses eight competencies covering wastewater treatment knowledge, engineering calculations, operational data interpretation and diagnosis, causal reasoning, counterfactual timeline projection, engineering judgment under operational constraints, uncertainty handling, and self-verification and correction. The complete benchmark is available at https://github.com/RunzeXu1314/TIMELINE.ENGINEERING.

Fig. 1b presents the benchmark results of 16 cloud-based AI models, 4 personal AI agents, and 1 locally deployed AI model running on two different devices. Across 55 configurations, overall scores ranged from 90.38% to 99.50%, with a median of 97.50%, indicating that all tested models met the baseline knowledge and reasoning requirements for council entry. Interestingly, engineering calculations achieved an average score of 99.86%, whereas uncertainty handling, engineering judgment under operational constraints, and timeline projection collectively accounted for 59.7% of all points lost (Fig. 1c). This disparity may arise because engineering calculations typically involve well-defined mathematical relationships, whereas operational decisions require AI models to reconcile incomplete observations, equipment limitations, and delayed process responses under continuously changing conditions.[6]

Given the consistently high scores, I paid particular attention to the time required to complete the benchmark (Fig. 1b). Increasing reasoning depth from low to high prolonged completion times in 16 of 17 paired comparisons, with a median increase of 44% and a median score improvement of only 1.25 percentage points. Such delays could accumulate substantially over successive rounds of council deliberation and thousands of timeline projection steps. Balancing the reasoning depth of individual councilors against the time required for collective deliberation will therefore be a central consideration in the further development of the Three-Council framework.

## What Future AI Systems Could Learn

Future AI training needs fresh, informative corpora rather than endless repetitions of routine outcomes.[7] As noted earlier, an original WWTP operating history often reads like a tedious story of routine compliance, recording few failures and little response to operational events. In Timeline Engineering, each time Timeline Engineers explore a historical timeline, they can test new ways to intervene in the past. These parameter adjustments generate timeline branches that represent a new kind of data, born of AI reasoning and natively readable by AI. Unlike passive compliance logs, each branch records both how plant variables change and why each decision was made under real operating constraints. I sincerely hope that over repeated rounds of branch projection, AI councilors will develop their own distinct understanding of wastewater treatment processes.

Naturally, these projected timeline branches will contain mistakes, yet such errors should be tolerated and preserved rather than discarded. Even flawed projections reveal where operational reasoning breaks down under complex plant dynamics. If future AI models can learn and examine the data of timeline branches left by earlier models and spot what is unreasonable or mistaken, that ability alone will prove the value of Timeline Engineering. In the long run, this growing archive may quietly fulfill the two proverbs that opened this viewpoint. “*Failure is the stepping stone to success*,” and “*Time reveals all things.*”

## Acknowledgments

This work was supported by National Natural Science Foundation of China (52400032), Natural Science Foundation of Jiangsu Province (BK20241534), the Hong Kong Research Grants Council (no. T21-604/19-R), and Hong Kong Innovation and Technology Commission (no. ITC-CNERC14EG03). The author thanks Gemini and ChatGPT for their assistance with language polishing and the preparation of Figure 1.

## Conflicts of Interest

The author declares no competing financial interest.